\documentclass[letterpaper]{article} 
\usepackage{aaai2027}
\nocopyright 
\usepackage[hyphens]{url} 
\usepackage{graphicx} 
\usepackage{natbib} 
\usepackage{caption} 
\usepackage{amsmath,amssymb}
\usepackage{booktabs}
\usepackage{multirow}
\newtheorem{proposition}{Proposition}
\newtheorem{corollary}{Corollary}

\newcommand{\actu}{\textsc{Act}}
\newcommand{\fone}{\textsc{Fuse-X}}
\newcommand{\ftwo}{\textsc{Fuse-C}}
\newcommand{\fplus}{\textsc{Fuse-X}$+\tau$}
\newcommand{\synthcw}{SynthCW}
\newcommand{\realcw}{RealCW}

\title{Context as Action: Composable Language Interventions\\for Time-Series World Models}
\author{
    Gary Simethy\corresponding,
    Daniel Ortiz-Arroyo,
    Petar Durdevic
}
\affiliations{
    Department of Energy, Aalborg University\\
    Esbjerg, Denmark\\
    \{gasi, doa, pdl\}@energy.aau.dk
}

\begin{document}
\maketitle

\begin{abstract}
Multimodal time-series forecasters typically \emph{fuse} text context into a series representation as an input feature. When text describes an intervention (such as a scheduled outage, price cap, or policy shock), we argue it should instead \emph{act} on a latent world model, just as actions do in model-based control. We build a two-stage JEPA world model whose predictor receives text events with externally provided onset timestamps on a causal timeline, affecting predictions only from each event's onset onward. At matched parameters, data, and training budget, we compare this actuation interface against one-shot cross-attention and concatenation fusion on our synthetic causal benchmark (\synthcw{}) and \realcw{}, a new semi-synthetic benchmark injecting language interventions with exact ground-truth effects into real series. Our main finding is a \emph{composition law}: the advantage is small for a single event, but grows with the number of composed interventions~$K$. Theory and a timing knockout (closing 36--42\% of the gap) trace this to onset timing: onset-blind summaries incur error growing linearly in~$K$. Adding numeric onsets to one-shot fusion suffices for ranking additive effects on \realcw{}, whereas our causal interface retains the lead on dynamical effects (\synthcw{}) and timed ranking. Across a $4\times$ capacity increase, tested fusion controls gain no average CRPS from text while actuation preserves its gain, and supports goal-conditioned intervention selection over discrete schedules as well as energy demand-response ranking.
\end{abstract}

\begin{links}
    \link{Code}{https://github.com/AAU-Multimodal-Reasoning-Research-Group/context-as-action}
\end{links}

\section{Introduction}

Real-world time-series forecasting increasingly comes with textual context, such as outage notices, promotion calendars, and policy announcements. Existing methods typically incorporate this text via \emph{fusion}, cross-attending or concatenating text embeddings into the series representation \citep{jin2024timellm,liu2024unitime,williams2024cik}. Fusion treats context as a correlational \emph{feature}.

Much operational context is instead an \emph{intervention}: a mechanism that takes effect at a stated time (``maintenance shutdown from 18:00'', ``price cap for 48 hours''). Latent world models in vision and robotics treat such inputs as \emph{actions} \citep{ha2018world,hafner2020dreamer,assran2023jepa}. Recent forecasting methods give text interventional semantics through sensitivity modulation or conditional generation \citep{xu2024fiats,gu2026tadiff}, yet none equips a learned latent world model with a language action space, composes timed language interventions, or selects among candidate interventions. We ask: \textbf{at matched parameters, data, and budget, when does treating context as an action beat treating it as a feature, and why?} Our answer is an empirical \emph{composition law} driven by onset timing.

\paragraph{Setup.} Our two-stage world model (\actu{}) pretrains an action-free JEPA patch encoder, then trains a stochastic predictor consuming text events (each paired with an externally provided numeric onset $\tau$) as timestamped tokens on a causal timeline, visible only at or after $\tau$. Matched one-shot fusion controls share the encoder, text embedder, data, and budget: \fone{} (cross-attention) and \ftwo{} (concatenation) receive text only, while \fplus{} adds numeric onsets before \fone{}'s one-shot fusion without query-time gating or causal masking, isolating onset \emph{information} from the tested \emph{interface} (\S\ref{sec:method}). We evaluate on two benchmarks we introduce with exact causal ground truth (\S\ref{sec:benchmarks}): \synthcw{} (synthetic structural causal series) and \realcw{} (leakage-safe verbalized interventions injected into public real series).

\paragraph{Findings.}
\begin{enumerate}
\item \textbf{Single events and observational context.} For one clean intervention on real dynamics, \actu{} and \fone{} perform comparably. On a real observational corpus with one correlational text per window, fusion wins outright (\S\ref{sec:scope}).
\item \textbf{Empirical composition law.} As composed interventions $K$ grow, \actu{}'s schedule-ranking correlation holds while onset-omitting fusion degrades: against \fone{}, the gap widens on \realcw{} from $+0.02$ ($K{=}1$) to $+0.10$ ($K{=}3$) and $+0.13$ ($46\%$) at $K{=}10$, and reaches $+0.18$ ($68\%$) on \synthcw{} ($K{>}3$ combines depth, magnitude, and extrapolation; \S\ref{sec:composition}).
\item \textbf{Timing mechanism and information vs.\ interface.} Any onset-blind summary incurs squared risk $\ge (H/6)\sum_j m_j^2$ over horizon $H$ for shift magnitudes $m_j$ (Prop.~\ref{prop:timing}), motivating the trend. A test-time timing knockout closes 36--42\% of the gap (Fig.~\ref{fig:mech}), confirming timing as a major driver. Onset-informed \fplus{} separates timing information from interface: on additive \realcw{}, onset information suffices for ranking (tie at $K{\le}2$; $+0.024$ gap at larger $K$), whereas on \synthcw{}'s dynamical effects and timed demand-response ranking, \actu{}'s causal interface retains the lead (\S\ref{sec:composition}).
\item \textbf{Scale and intervention selection.} At $4\times$ capacity, these contrasts replicate and tested fusion controls gain no average CRPS from text at either scale (including \fplus{} at $4\times$), while \actu{} preserves its gain (\S\ref{sec:scale}). \actu{} also wins discrete-menu intervention selection (beating \fone{}, while \ftwo{} fails to beat taking no action, or no-op, on \realcw{}) and ranks timed demand-response schedules best, though top-ranked schedule regret still trails no-op for all models (\S\ref{sec:planning}).
\end{enumerate}

\paragraph{Contributions.}
\textbf{(1)} A context-as-action interface for timed text events, evaluated at matched parameters against one-shot fusion;
\textbf{(2)} an empirical composition law to $K{=}10$, backed by an onset-blind timing bound (Prop.~\ref{prop:timing}) and knockout, fixed-severity, onset-informed, and $4\times$-scale diagnostics;
\textbf{(3)} \synthcw{} and \realcw{}, two benchmarks with exact causal and counterfactual ground truth on synthetic and public real series (leakage-safe); and
\textbf{(4)} discrete-menu intervention selection, an energy demand-response ranking study, and an explicit map of where fusion wins.

\section{Related Work}

\paragraph{Context-aided forecasting by fusion.} Time-LLM \citep{jin2024timellm}, UniTime
\citep{liu2024unitime}, ChatTime \citep{wang2025chattime}, and related event-reasoning or LLM-agent
pipelines \citep{eventreasoning2026,timecap2025} align, concatenate, or prompt text alongside time
series. Paired text-series benchmarks such as Time-MMD \citep{liu2024timemmd}, Time-IMM
\citep{chang2025timeimm}, CiK \citep{williams2024cik}, LLM event benchmarks \citep{leaf2026}, and
concurrent TimesX \citep{liu2026timesx} evaluate the same paradigm: treating text as a feature to
fuse or a prompt. Rather than proposing another backbone, we hold the model, data, and budget fixed
and isolate \emph{how} text enters the predictor (plus an onset-informed control isolating \emph{what}
timing information it receives). Earlier work found that removing text from several LLM-based
forecasters rarely hurts and often helps \citep{tan2024useful}. Our scaling experiments explain why:
a \emph{fusion} pathway can minimize forecasting loss with zero average CRPS benefit from text at
every capacity we tested, whereas the same text under an \emph{action} interface keeps earning its
gain (\S\ref{sec:scale}). Recent analyses report closely related failure modes, showing that fusion
text branches can collapse to content-independent transforms \citep{nguyen2026textcollapse} or
over-attend to irrelevant tokens \citep{li2026tess}.

\paragraph{World models and JEPA.} Latent world models learn action-conditioned dynamics for control
\citep{ha2018world,hafner2020dreamer}. Joint-embedding predictive architectures (JEPAs) predict
directly in latent space without pixel or sample reconstruction \citep{lecun2022path,assran2023jepa},
extending to time-series representation learning \citep{ennadir2025tsjepa} and latent-space planning:
DINO-WM plans goal-conditioned actions purely in latent space \citep{zhou2024dinowm}, and V-JEPA~2
scales video JEPA to zero-shot robotic manipulation \citep{assran2025vjepa2}. We bring this action
interface to time-series \emph{text events}. Prior time-series JEPAs predict or classify events
rather than conditioning on them as actions \citep{ennadir2025tsjepa,petersen2026hepa}, and prior
language-guided planning translates text into numeric disturbances for a classical controller
\citep{wu2025instructmpc} rather than selecting language interventions over learned latent dynamics.

\paragraph{Causal and counterfactual time series.} \citet{yu2024structured} study compositional
sequential interventions over time, and causal foundation models with interventional priors
\citep{interventional2026} model interventions as latent actions; however, both operate on
structured, non-linguistic action spaces without language inputs, fusion baselines, or intervention
selection. In language-conditioned forecasting, TADiff conditions diffusion on textual future events
\citep{gu2026tadiff} and FIATS modulates a forecaster's sensitivity to text \citep{xu2024fiats}, yet
neither learns action-conditioned latent dynamics, composes multiple timed interventions, or selects
among them. Finally, a recent survey highlights semi-synthetic benchmarks with known data-generating
processes as a key gap in causal time-series evaluation \citep{tsreasoning2025}; \realcw{} directly
addresses this gap with exact per-event effect vectors and counterfactuals. Table~\ref{tab:position}
summarizes the positioning.

\begin{table}[t]
\centering
{\small
\setlength{\tabcolsep}{2pt}
\begin{tabular}{lcccc}
\toprule
 & text role & act.\ dyn. & comp. & selects \\
\midrule
Time-LLM, UniTime & feature & -- & -- & -- \\
FIATS & sensitivity & -- & -- & -- \\
TADiff & condition & -- & -- & -- \\
TS-JEPA, HEPA & pred.\ target & -- & -- & -- \\
InstructMPC & disturbance & classical & -- & $\checkmark$ \\
Yu et al.\ (2024) & (none) & $\checkmark$ & struct. & -- \\
DINO-WM, V-JEPA~2 & (none) & $\checkmark$ & -- & $\checkmark$ \\
\midrule
\actu{} (ours) & timed action & $\checkmark$ & lang. & $\checkmark$ \\
\bottomrule
\end{tabular}}
\caption{Positioning (see \S2 for citations). \emph{text role}: how language enters the model;
\emph{act.\ dyn.}: learned action-conditioned latent dynamics; \emph{comp.}: composes multiple
timed interventions (structured vs.\ language); \emph{selects}: selects interventions by predicted outcome.
Prior work fuses text as a feature, composes non-linguistic interventions, uses text without action-conditioned dynamics, or selects without a language action space.}
\label{tab:position}
\end{table}

\section{Method: Events as Actions on a Latent World Model}
\label{sec:method}

\paragraph{Two-stage world model.} Stage~1 pretrains a patch encoder $e_\theta$ (patch length 16;
6-layer transformer with $d{=}256$, or 8 layers with $d{=}512$ at the $4\times$ scale) using a JEPA
objective: masked latent prediction plus a multi-step latent rollout term, regularized toward an
isotropic Gaussian via a sketched Epps--Pulley normality test over random projections. Because
per-patch LayerNorm erases each patch's level and volatility (verified by a linear probe in the
supplement), we preserve scale by feeding patch statistics as inputs and training an auxiliary
scale-regression target. The encoder is then \emph{frozen}. Stage~2 trains a stochastic predictor
$P_\phi$ (6 layers, 8 heads) that takes context latents $z_{1:n_c}=e_\theta(x_{1:t_c})$ and an event
set $E=\{(u_j,\tau_j)\}$, where each text embedding $u_j$ comes from a frozen MiniLM sentence
encoder \citep{wang2020minilm} paired with an externally provided onset $\tau_j$, and outputs hidden
states at horizon query times. A conditional-mean head anchors the point forecast, a flow-matching
residual head (3-layer velocity MLP, 8 ODE steps) models uncertainty around it, and a Gaussian patch
decoder maps latents back to signal space. During training, per-sample null-event masking (rate
$0.5$) gives every batch paired with- and without-context gradient signal, alongside a light
cross-modal alignment term that grounds event embeddings in future latents.

\begin{figure}[t]
\centering
\includegraphics[width=\columnwidth]{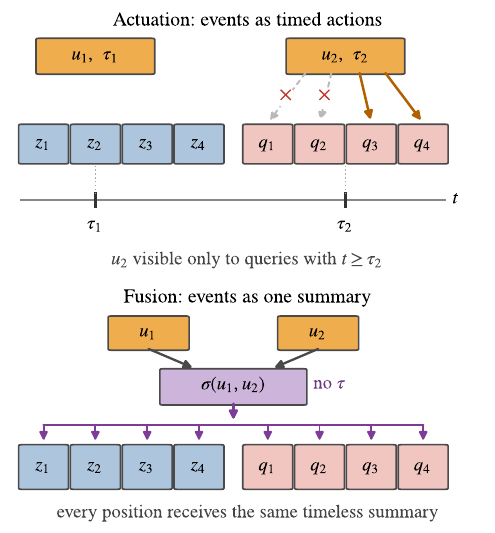}
\caption{Where text enters. \emph{Top} (\actu{}): events are timestamped tokens on a merged
block-causal timeline, visible only to queries at or after their onset $\tau$. \emph{Bottom}
(one-shot fusion): events are summarized once without onsets, so every horizon position receives
the same timeless summary.}
\label{fig:concept}
\end{figure}

\paragraph{Actuation (\actu{}).} Event tokens join the series patches on a single \emph{merged
timeline} (Fig.~\ref{fig:concept}, top). Each event token carries its continuous timestamp $\tau_j$,
a type embedding (announced-future vs.\ past), and a rotary (RoPE-style) time encoding. A
block-causal attention mask ($t_{\text{key}} \le t_{\text{query}}$) ensures that an announced event
influences horizon queries only at or after its onset, and nothing before. This brings the standard
action pathway of latent world models \citep{hafner2020dreamer} to language events.

\paragraph{Fusion controls.} \fone{} cross-attends event tokens into context once (without timestamps
or query-time dependence) before predicting, while \ftwo{} concatenates a pooled event embedding to
every patch with timestamps zeroed, matching the two standard one-shot fusion patterns
\citep{jin2024timellm,liu2024unitime}. Both share $e_\theta$, embedder, heads, decoder, data,
optimizer, and budget, matching parameters within $0.5\%$ (\actu{}/\ftwo{}: 9.24M; \fone{}: 9.28M).
To separate onset \emph{information} from one-shot \emph{interface}, \fplus{} adds each onset $\tau_j$
as a sinusoidal token feature ($+0.2\%$ parameters) before the same cross-attention, without
query-time gating or causal masking (outside the onset-blind class in \S\ref{sec:theory}). Because timeline
placement, query-dependent access, and causal masking enter \actu{} together without a matched
query-dependent, causally masked fusion baseline, our conclusions apply specifically to the timed
interface versus the one-shot fusion interfaces tested.

\section{Why Timing Separates Onset-Blind Summaries}
\label{sec:theory}

When a predictor summarizes text events without their onsets, it knows \emph{which} interventions occur but not \emph{when} each takes effect, so every added event introduces another unknown onset. Consider a scalar trajectory $z^*(t;S) = b(t;c) + \sum_{j=1}^K \psi(t-\tau_j; u_j)$ over horizon $[0,H)$ given context $c$ and schedule $S=\{(u_j,\tau_j)\}_{j=1}^K$ (for vector latents, replace squares with squared norms), with event-free baseline $b(t;c)$ and causal effect $\psi$ ($\psi(s;u)=0$ for $s<0$; for level shifts, $\psi(s;u)=m(u)\,\mathbf{1}[s\ge0]$).

Let $\mathbb{F}$ denote the \textbf{onset-blind summary class} $\hat z_f(t)=f(t,c,\sigma(u_1,\dots,u_K))$, where $\sigma$ is any permutation-invariant summary of event contents without onsets. This restricts available \emph{information}, not fusion architectures in general: \fone{} and \ftwo{} lie in $\mathbb{F}$ by construction, whereas \fplus{} (and any timestamp-aware, query-conditioned fusion model) lies outside $\mathbb{F}$ by design. Let $\mathbb{A}$ be the idealized \textbf{actuation class} $\hat z_g(t)=g(t,c,S)$, where event $j$ affects only $t\ge\tau_j$.

\begin{proposition}[Onset-blind timing lower bound]
\label{prop:timing}
Fix contents with scalar level-shift magnitudes $m_j=m(u_j)\neq0$ and let onsets be i.i.d.\ $\mathrm{Unif}[0,H)$,
independent of contents. Every $f\in\mathbb{F}$ satisfies
$\;\mathbb{E}_S\!\int_0^H\!\big(\hat z_f(t)-z^*(t;S)\big)^2 dt \;\ge\; \tfrac{H}{6}\sum_{j=1}^K m_j^2,$
while $\inf_{g\in\mathbb{A}}$ of the same risk is $0$.
\end{proposition}

\emph{Proof sketch.} Given $c$ and $\sigma(u_{1:K})$ (independent of onsets), the squared-risk minimizer is the onset-marginal mean $b(t;c)+\sum_j m_j t/H$, with residual variance $\sum_j m_j^2\,p(t)(1{-}p(t))$ ($p(t){=}t/H$), integrating to $\tfrac{H}{6}\sum_j m_j^2$. In contrast, $\mathbb{A}$ observes each $\mathbf{1}[t\ge\tau_j]$ and realizes the target (expressivity, not finite-sample learning; full proof and general-shape extension in suppl.). $\square$

Under fixed $m_j$, this bound grows linearly in $K$; under fixed total magnitude ($m_j{=}m/K$), it becomes $Hm^2/(6K)$ and shrinks as $1/K$, so Prop.~\ref{prop:timing} does not predict the fixed-severity growth in \S\ref{sec:composition}.

\begin{corollary}[Onset-blind ranking obstruction]
\label{cor:ranking}
In goal-conditioned schedule ranking, any $f\in\mathbb{F}$ assigns identical predictions to schedules differing only in onsets, capping Pearson correlation by $\sqrt{1-\rho_K}$, where $\rho_K$ is the share of between-schedule outcome variance due to timing (suppl.); under level shifts, timing variance sums over the $K$ events. Idealized $\mathbb{A}$ has no such obstruction.
\end{corollary}

Because $\rho_K$ is unmeasured and we report Spearman correlation, Prop.~\ref{prop:timing} and Cor.~\ref{cor:ranking} motivate the empirical composition trend rather than deriving exact Spearman gaps. Caveats: (i)~\fone{}/\ftwo{} are only approximately onset-blind since text mentions coarse relative onsets (``in about $N$ hours'') via a frozen encoder; (ii)~summarizing many contents is a separate bottleneck; and (iii)~\fplus{} lies outside $\mathbb{F}$, so \actu{} vs.\ \fplus{} gaps are purely empirical (\S\ref{sec:composition}).

\section{Benchmarks with Exact Ground Truth}
\label{sec:benchmarks}

Evaluating whether a model uses events causally requires counterfactual ground truth that observational corpora lack. We introduce two complementary benchmarks (detailed in the supplement).

\paragraph{\synthcw{}.} \synthcw{} is built on a stochastic latent structural causal model (SCM) with seven intervention families (level shifts, trend breaks, pulses, variance shifts, and saturation caps) plus zero-effect \emph{null-confounder} distractors (full E1--E8 taxonomy in suppl.), verbalized via paraphrased templates across five domains (energy, retail, traffic, clinical, finance). Ground truth includes per-event leave-one-out effect vectors and exact counterfactual trajectories under identical noise.

\paragraph{\realcw{}.} \realcw{} pairs public real base series (electricity, solar, and M4-competition series; \citealp{makridakis2020m4,godahewa2021monash,ansari2024chronos}) with \emph{injected} verbalized interventions from the additive families plus null confounders. Because effects are injected and text is synthesized from each event rather than retrieved, effect vectors and counterfactuals are \emph{exact} on real dynamics and leakage-safe (suppl.). For example, a \realcw{} event reads: ``\emph{Policy update from the grid operator: grid load will settle at a substantial reduction in about 12 hours.}'' Each text states the event family, channel, direction, a qualitative severity word (\emph{slight}/\emph{moderate}/\emph{substantial} for $0.5$/$1$/$2$), and the onset rounded to the hour, never the numeric magnitude. For matched inputs, both \actu{} and \fplus{} receive exact onset $\tau$ (timeline timestamp vs.\ token feature), while \fone{}/\ftwo{} take text only as onset-omitting baselines.

\paragraph{Hold-outs and scope.} At test time, we hold out half of the verbalization templates per event type, entire (type, severity, domain) combinations, the \realcw{} base series, and compositions beyond $K{=}3$ (training uses $1$--$3$ events). All intervention types, effect mechanisms, and timing patterns appear in training, and noisy onsets are untested. A purely observational corpus (\S\ref{sec:scope}) and an LLM-benchmark scan are detailed in the supplement.

\section{Experiments}
\label{sec:experiments}

\subsection{Setup and metrics}
\label{sec:setup}

Comparisons use matched parameters (\S\ref{sec:method}), data, and budget on held-out test splits; we report mean$\pm$sd over seeds and paired tests where applicable. Unless noted otherwise, results use our base model scale ($1\times$, $d{=}256$; 40k Stage-2 steps on \synthcw{}, 20k on \realcw{}), with $4\times$ capacity ($d{=}512$) tested in \S\ref{sec:scale}. Primary $1\times$ contrasts (composition, timing knockout, attribution, selection, single-event grounding, and \fplus{}) use 7 seeds; remaining runs ($4\times$ capacity and \ftwo{}) use 3. We track five metrics:
\emph{(i)~Forecast quality} (M1): sample-based continuous ranked probability score (CRPS; lower is better) of the probabilistic forecast.
\emph{(ii)~Context benefit} (M3): relative CRPS gain from text, $(\mathrm{M2}-\mathrm{M1})/\mathrm{M2}$, where M2 is the CRPS with events masked out (positive means text helps).
\emph{(iii)~Causal attribution}: ablate one event and compare the forecast change to its ground-truth effect vector, reporting cosine alignment on causal events and the \emph{over-attribution ratio} (response magnitude on null confounders relative to causal events; lower is better).
\emph{(iv)~Schedule ranking}: Spearman correlation between predicted and true goal distances across 40 random $K$-event schedules per episode (shared pools across models); unlike raw selection regret, it resists selection noise (the optimizer's curse).
\emph{(v)~Selection regret}: execute the chosen schedule in the exact generator (oracle regret $0$) and measure normalized distance to the goal.
We do not claim large raw CRPS gains: at matched capacity with a frozen sentence encoder, all classes share a similar CRPS ceiling and under-apply true effects; this design measures the \emph{contrast} between interfaces. Full protocols, a notation glossary, and all additional results (including negatives) appear in the supplement.

\subsection{Causal use of single events}
\label{sec:attribution}

\begin{figure}[t]
\centering
\includegraphics[width=\columnwidth]{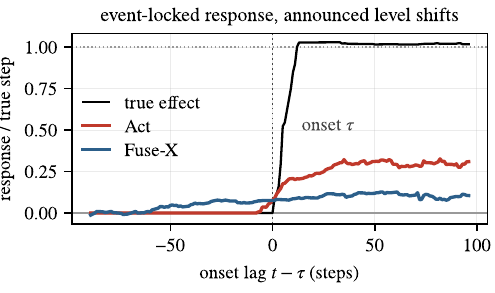}
\caption{Event-locked causal response. For every announced level shift in the first 300 test
episodes (no selection; $n{=}32$; seed-0), the change in mean forecast from ablating that event, sign-aligned and normalized by the true step, averaged at lag $t-\tau$. \actu{} concentrates \emph{after} onset ($+.003$ pre vs.\ $+.262$ post; structural from the block-causal mask, residual Monte Carlo noise; replicates on \realcw{}, $n{=}101$, suppl.). \fone{} responds \emph{before} onset ($+.039$) and applies less after ($+.103$). Both under-apply the step, matching Table~\ref{tab:attr}.}
\label{fig:qual}
\end{figure}

On \synthcw{} test (Table~\ref{tab:attr}), \actu{} aligns with ground-truth causal effects $17$--$32\%$ better than fusion and over-attributes to null confounders $32$--$40\%$ less, consistent with prior evidence that fusion over-attends to distracting text \citep{nguyen2026textcollapse,li2026tess}. On \realcw{} single events at the same matched default weight ($\lambda_{\text{xmod}}{=}0.2$, 7 seeds, 500 test episodes), \actu{} also holds a modest edge in alignment ($0.346{\pm}.021$ vs.\ $0.308{\pm}.020$ for \fone{} and $0.308{\pm}.026$ for \fplus{}) and null-robustness ($0.368$ vs.\ $0.439$ and $0.426$), and stays insensitive across $\lambda_{\text{xmod}}{\in}\{0.2,0.5,1.0\}$ (suppl.). Even so, we treat real single-event grounding as a modest edge rather than the headline result; with a single \emph{correlational} scenario text (\S\ref{sec:scope}), fusion wins outright. Figure~\ref{fig:qual} shows the mechanism behind these scores: \actu{} switches on at the announced onset and captures $2.5\times$ more of the true step, whereas \fone{}'s response partly \emph{precedes} the event.

\begin{table}[t]
\centering
{\small
\setlength{\tabcolsep}{2pt}
\begin{tabular}{lccc}
\toprule
 & \actu{} & \fone{} & \ftwo{} \\
\midrule
Attribution $\cos$ $\uparrow$ & $\mathbf{0.213{\pm}.032}$ & $0.161{\pm}.025$ & $0.182{\pm}.028$ \\
Over-attribution $\downarrow$ & $\mathbf{0.278}$ & $0.465$ & $0.407$ \\
\midrule
CRPS M1 $\downarrow$ & $\mathbf{0.360{\pm}.004}$ & $0.371{\pm}.007$ & $0.366{\pm}.001$ \\
Context benefit M3 $\uparrow$ & $\mathbf{+.021{\pm}.009}$ & $-.001{\pm}.006$ & $-.003{\pm}.003$ \\
\bottomrule
\end{tabular}}
\caption{\synthcw{} test (7 seeds; \ftwo{} 3). \actu{} uses events more correctly (attribution aligned
with true effects) and more robustly (less attribution to null confounders), is the only class with a
context benefit (M3) distinguishable from zero, and wins CRPS.}
\label{tab:attr}
\end{table}

\subsection{The composition law}
\label{sec:composition}

\begin{figure*}[t]
\centering
\includegraphics[width=0.82\textwidth]{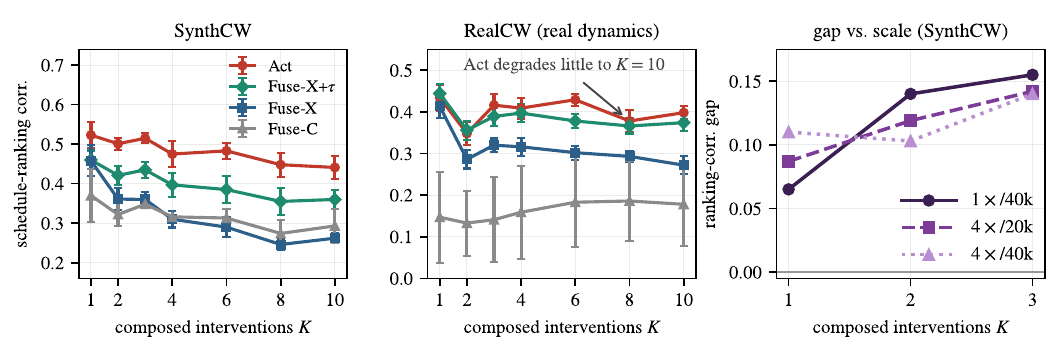}
\caption{The composition law: schedule-ranking correlation vs.\ composed interventions $K\in\{1,2,3,4,6,8,10\}$ (7 seeds, \ftwo{} 3; test; $K{>}3$ exceeds training). \emph{Left} (\synthcw{}): \actu{} degrades little to $K{=}10$; \fplus{} stays ${\sim}0.08$ below; \fone{} declines steeply. \emph{Middle} (\realcw{}): \fplus{} tracks \actu{} at shallow $K$ and trails beyond training; the \actu{}$-$\fone{} gap grows to $+0.13$. \emph{Right}: the gap replicates across $4\times$ capacity and $2\times$ budget ($\ge +0.14$ at $K{=}3$).}
\label{fig:ksweep}
\end{figure*}

We test whether each model \emph{ranks intervention schedules} by their true outcome: for each episode we sample a target trajectory (the true outcome of a hidden schedule) and 40 random $K$-event schedules varying type, sign, severity, and onset, then measure Spearman correlation between predicted and true goal distances (Fig.~\ref{fig:ksweep}, Table~\ref{tab:ksweep}).

\begin{table}[t]
\centering
{\small
\begin{tabular}{clccc}
\toprule
 & $K$ & \actu{} & \fone{} & gap \\
\midrule
\multirow{4}{*}{\synthcw{}}
 & 1 & $\mathbf{0.523}$ & $0.458$ & $+0.065$ \\
 & 2 & $\mathbf{0.501}$ & $0.361$ & $+0.140$ \\
 & 3 & $\mathbf{0.515}$ & $0.360$ & $+0.155$ \\
 & 10 & $\mathbf{0.441}$ & $0.262$ & $+0.179$ \\
\midrule
\multirow{4}{*}{\realcw{}}
 & 1 & $0.434$ & $0.413$ & $+0.021$ \\
 & 2 & $\mathbf{0.348}$ & $0.286$ & $+0.062$ \\
 & 3 & $\mathbf{0.416}$ & $0.320$ & $+0.096$ \\
 & 10 & $\mathbf{0.398}$ & $0.272$ & $+0.126$ \\
\bottomrule
\end{tabular}}
\caption{Schedule-ranking correlation vs.\ $K$ (7 seeds; \ftwo{} and \fplus{} in Fig.~\ref{fig:ksweep}, suppl.). Against onset-omitting \fone{}, the gap widens to $+0.13$--$0.18$ ($46$--$68\%$ relative) at $K{=}10$, $3\times$ past training (motivated by Cor.~\ref{cor:ranking}; \fplus{} ties \actu{} at $K{\le}2$ on \realcw{} and trails by $+0.024$ at larger $K$).}
\label{tab:ksweep}
\end{table}

\begin{figure*}[t]
\centering
\includegraphics[width=0.82\textwidth]{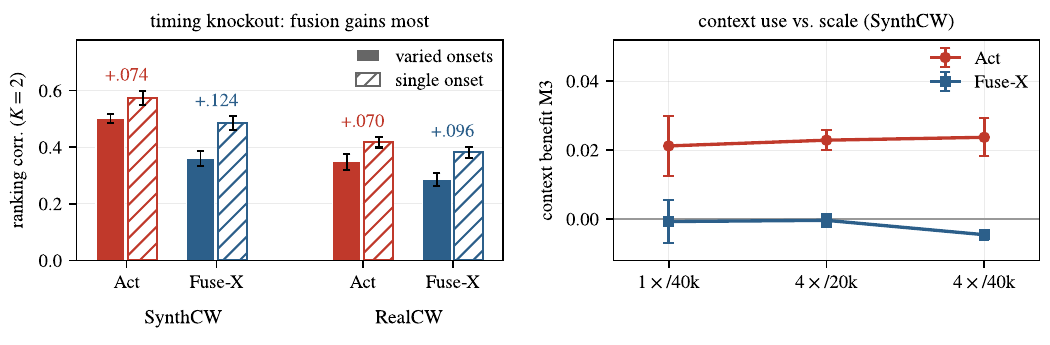}
\caption{The mechanism, visually. \emph{Left:} removing onset variance at $K{=}2$ lifts \fone{} most ($+.124$/$+.096$ vs.\ \actu{}'s $+.074$/$+.070$), supporting the timing mechanism; the residual reflects content composition and interface differences (suppl.). \emph{Right:} context benefit M3 across scale/budget: tested fusion's M3 is $\approx0$ everywhere while \actu{}'s holds (Table~\ref{tab:scale}).}
\label{fig:mech}
\end{figure*}

Three patterns stand out. (i)~On \synthcw{}, the \actu{}--\fone{} gap roughly doubles from $K{=}1$ to $K{=}2$, persists at $K{=}3$, and reaches $+0.179$ ($68\%$ relative) at $K{=}10$; because $K{>}3$ exceeds the $1$--$3$-event training range, it combines composition depth, cumulative magnitude, and extrapolation. (ii)~On \realcw{}, the gap against onset-omitting \fone{} grows through $K{=}3$ ($+0.021\!\to\!+0.062\!\to\!+0.096$, or $5\%\!\to\!22\%\!\to\!30\%$ relative) and reaches $+0.126$ ($46\%$) at $K{=}10$, though onset-informed \fplus{} closes most of this \realcw{} gap below. (iii)~This empirical trend aligns qualitatively with the onset-blind obstruction of Cor.~\ref{cor:ranking}, although the theory bounds squared risk rather than Spearman correlation. \actu{} exceeds \fone{} on all 7/7 seeds at every $K$ on \synthcw{} and every $K{\ge}2$ on \realcw{} (one-sided paired Wilcoxon $p{=}0.008$, the exact 7-pair floor; tests across $K$ share episodes), with disjoint seed ranges for $K{\ge}4$ on both benchmarks.

\paragraph{Timing knockout and controls.} Prop.~\ref{prop:timing} motivates a test-time knockout on the same trained checkpoints: assign every menu action a single shared mid-horizon onset ($0.5H$) while redrawing shared targets, goals, and 40-schedule pools. Fig.~\ref{fig:mech} (left) confirms the directional prediction: at $K{=}2$, the gap drops by $36\%$ (\synthcw{}) and $42\%$ (\realcw{}), with \fone{} gaining most ($+0.124/{+}0.096$ vs.\ $+0.074/{+}0.070$ for \actu{}; suppl.). Because fixing onsets also alters task difficulty and pool geometry, 36--42\% supports timing as a major contributor rather than giving a unique variance decomposition, with the remainder reflecting content composition and interface differences. On a non-additive saturation menu outside Prop.~\ref{prop:timing} (\synthcw{}, \actu{} vs.\ \fone{}; \fplus{} not run), the gap still widens ($+0.04\!\to\!+0.11\!\to\!+0.14$) while the knockout fails to close it ($-5\%$; suppl.). To separate composition depth from total perturbation size, we scale each event's severity by $1/K$ over $K{\in}\{1,2,3,4,6,8,10\}$: in the in-distribution $K{\le}3$ regime, the gap still grows at $92$--$126\%$ of its unscaled value with a larger relative lead (an empirical gain, since Prop.~\ref{prop:timing}'s bound shrinks as $1/K$ when $m_j{=}m/K$). For $K{\ge}4$, where scaled severities fall below the training minimum (partially from $K{=}4$, fully from $K{=}6$), $69$--$82\%$ of the deep gap remains, showing that part of the $K{>}3$ growth stems from cumulative magnitude and extrapolation (7 seeds; suppl.).

\paragraph{Timing information vs.\ causal interface (\fplus{}).} Giving \fone{} numeric onsets isolates onset \emph{information} from one-shot fusion, splitting the result by benchmark (Fig.~\ref{fig:ksweep}). On additive \realcw{}, \fplus{} ties \actu{} for $K{\le}2$ and trails only slightly at larger $K$ ($+0.024$, $p{=}0.021$), showing that onset information alone largely closes the \realcw{} ranking gap against \fone{}. On \synthcw{} (which mixes additive shifts/pulses with state-dependent variance), onsets close $43\%$ of the $K{=}2$ gap, yet \actu{} keeps a $+0.06$--$0.10$ lead at every $K$ (each $\ge 3\sigma$, 7 seeds; suppl.). Even on \realcw{}, \fplus{} leaks ${\sim}14\times$ more response \emph{before} onset ($+.068$ vs.\ $+.005$; seed-0, suppl.) and trails \actu{} on timed demand-response ranking ($0.256$ vs.\ $0.311$, $p{=}0.005$; \S\ref{sec:planning}). We restrict \fplus{} to the main composition, scaling, and demand-response benchmarks (omitting the auxiliary saturation and interval-width probes). Since \actu{} bundles timeline placement, query-dependent access, and causal masking without a matching query-dependent fusion control, our findings apply to this timed interface versus one-shot fusion rather than claiming the world-model architecture is necessary.

\subsection{Robustness to scale}
\label{sec:scale}

When we scale \synthcw{} models to $4\times$ capacity ($d{=}256{\to}512$; 8 encoder and 8 predictor layers; 20k and 40k Stage-2 steps), Table~\ref{tab:scale} shows that both the composition gap ($+0.065$ to $+0.155$; non-monotonic at $4\times$/40k) and null-robustness ($1.6$--$1.9\times$) replicate across configurations, while the attribution lead returns at the matched 40k budget. Notably, tested fusion controls gain \emph{no average CRPS benefit} from text at either scale: \fone{}'s M3 stays near zero at $1\times$ ($-.001{\pm}.006$) and $4\times$ ($-.000$, $-.005$), as does \fplus{} at $4\times$/40k ($+.001{\pm}.004$; suppl.), even though fusion still reacts to events (Fig.~\ref{fig:qual}, Table~\ref{tab:attr}), whereas \actu{}'s M3 remains positive ($+.021$ to $+.024$; Fig.~\ref{fig:mech}, right). Higher decoded CRPS at $4\times$ reflects fixed head width: widening the heads with $d$ restores $1\times$-level CRPS ($0.431\!\to\!0.353{\pm}.005$) while \actu{}$<$\fone{} holds (2/3 seeds; suppl.).

\begin{table}[t]
\centering
{\small
\setlength{\tabcolsep}{2pt}
\begin{tabular}{lccc}
\toprule
\actu{}/\fone{} & $1\times$/40k & $4\times$/20k & $4\times$/40k \\
\midrule
rank $K{=}1$ & $.523/.458$ & $.463/.376$ & $.484/.374$ \\
rank $K{=}2$ & $.501/.361$ & $.412/.293$ & $.451/.348$ \\
rank $K{=}3$ & $.515/.360$ & $.445/.303$ & $.482/.342$ \\
gap ($1/2/3$) & $+.07/.14/.16$ & $+.09/.12/.14$ & $+.11/.10/.14$ \\
M3 & $+.021/{-}.001$ & $+.023/{-}.000$ & $+.024/{-}.005$ \\
attr.\ $\cos$ & $.21/.16$ & $.13/.12$ & $.18/.12$ \\
over-attr. & $.28/.47$ & $.27/.52$ & $.30/.49$ \\
\bottomrule
\end{tabular}}
\caption{Scale robustness across $4\times$ capacity and $2\times$ budget (full table in suppl.). Rows 1--3 show absolute ranking correlations (\actu{}/\fone{}; rounded gaps in row 4); absolute ranking holds at $4\times$/40k. Fusion's M3 is $\approx0$ at every scale; $4\times$ is 3 seeds, $1\times$ is 7.}
\label{tab:scale}
\end{table}

\subsection{From causal use to intervention selection}
\label{sec:planning}

An actuated world model supports goal-conditioned intervention selection over discrete menus natively, whereas onset-blind summaries ($\mathbb{F}$) face a ranking obstruction (Cor.~\ref{cor:ranking}). Given a goal trajectory, each model selects the candidate with the smallest predicted distance to the goal, which we execute in the exact generator (open-loop evaluation, not closed-loop control; oracle regret $0$).

\paragraph{Goal-conditioned selection.} On \synthcw{} (46 timed actions) and \realcw{} (37), \actu{} achieves the lowest selection regret ($0.754$, $0.765$ vs.\ no-op $0.991$, $0.976$; Table~\ref{tab:planning}), closing ${\approx}22$--$24\%$ of the gap between no-op and the oracle ($1.7\times$ and $2.9\times$ \fone{}'s share) while still leaving room to the oracle. \fone{} beats no-op on both benchmarks ($0.855$, $0.902$), whereas \ftwo{} fails to beat no-op on \realcw{} ($1.012$ vs.\ $0.976$, rank $0.194$). Reacting to text alone is not enough: on \synthcw{}, \ftwo{} responds to events (attr.\ $\cos$ $0.182$) yet selects worst, because selection requires tracking both magnitude and timing.

\begin{table}[t]
\centering
{\small
\setlength{\tabcolsep}{1.2pt}
\begin{tabular}{lccc}
\toprule
 & \actu{} & \fone{} & \ftwo{} \\
\midrule
\synthcw{} regret $\downarrow$ & $\mathbf{0.754{\pm}.040}$ & $0.855{\pm}.019$ & $0.899{\pm}.049$ \\
\synthcw{} act.-rank $\uparrow$ & $\mathbf{0.718{\pm}.017}$ & $0.660{\pm}.017$ & $0.596{\pm}.073$ \\
\realcw{} regret $\downarrow$ & $\mathbf{0.765{\pm}.051}$ & $0.902{\pm}.028$ & $1.012{\pm}.030$ \\
\realcw{} act.-rank $\uparrow$ & $0.531{\pm}.030$ & $0.502{\pm}.030$ & $0.194{\pm}.125$ \\
\midrule
DR rank, $K{=}1$ $\uparrow$ & $0.236{\pm}.017$ & $0.216{\pm}.035$ & $0.050{\pm}.042$ \\
DR rank, $K{=}2$ $\uparrow$ & $\mathbf{0.311{\pm}.023}$ & $0.230{\pm}.026$ & $0.090{\pm}.044$ \\
DR regret, $K{=}1$ $\downarrow$ & $0.708{\pm}.032$ & $0.789{\pm}.036$ & $0.824{\pm}.021$ \\
DR regret, $K{=}2$ $\downarrow$ & $1.062{\pm}.054$ & $1.203{\pm}.034$ & $1.281{\pm}.032$ \\
\bottomrule
\end{tabular}}
\caption{Intervention selection over discrete menus (7 seeds; \ftwo{} 3; \fplus{} in suppl.). Top: goal-conditioned selection; no-op/random regrets $0.991$/$1.124$ (\synthcw{}), $0.976$/$1.146$ (\realcw{}), oracle $0$. \actu{} achieves lowest realized regret; \fone{} beats no-op, while \ftwo{} fails to beat no-op on \realcw{}. Bottom: demand-response (DR) ranking and argmin regret (no-op $0.666$/$0.983$ at $K{=}1$/$2$; \fplus{} rank $0.211$/$0.256$, regret $0.768$/$1.127$). Every model's DR regret trails no-op (optimizer's curse), matching ranking order; DR thus supports ranking, not realized control.}
\label{tab:planning}
\end{table}

\paragraph{Energy demand-response case study.} In a simulated grid task on real electricity load, an operator steers demand toward a target profile using a discrete set of load-reduction (curtailment) or load-increase notices (Table~\ref{tab:planning}, bottom). For a single curtailment ($K{=}1$), \actu{} and \fone{} perform similarly ($0.236$ vs.\ $0.216$). For timed, mixed-sign load-shifting ($K{=}2$), \actu{} ranks schedules best ($0.311$ vs.\ $0.230$, and ahead of \fplus{} at $0.256$, $p{=}0.005$). However, selecting the top-ranked schedule still yields higher regret than no-op for \emph{every} model ($0.708$--$0.824$ vs.\ $0.666$ at $K{=}1$; $1.062$--$1.281$ vs.\ $0.983$ at $K{=}2$) due to the optimizer's curse, while preserving the ranking order. Demand response thus supports candidate \emph{ranking} rather than realized utility (seen in goal-conditioned selection above).

\subsection{Scope: where fusion wins}
\label{sec:scope}

Four findings define where each interface applies. (i)~For a single clean intervention on real dynamics, \actu{} and \fone{} are comparable ($K{=}1$; single-magnitude DR). (ii)~On a paired observational corpus from CAF-7M \citep{zheng2026caf} (electricity/solar windows with one LLM-written scenario text each, onsets rule-parsed at $99\%$, no counterfactuals), \fone{} gains more forecast benefit than \actu{} (M3 $+0.016$ vs.\ $+0.002$; paired $p{\approx}3{\times}10^{-49}$ over $3{,}000$ windows $\times$ 3 seeds, equal CRPS; suppl.), showing that correlational context favors fusion. (iii)~For purely additive effects like canonical \realcw{}, pairing a forecaster with a learned text-to-effect module (given the onset) is a natural alternative, consistent with \fplus{} matching \actu{} on shallow \realcw{} ranking; it struggles on state-dependent and composed dynamical effects (\synthcw{}, where \actu{} leads \fplus{} by $+0.06$--$0.10$), and we do not claim the world-model architecture is necessary. (iv)~State-dependent (variance/saturation) effects do not show up in mean attribution: on an interval-width probe (\actu{} vs.\ \fone{}; \fplus{} not run), \actu{} widens intervals for announced volatility ($+.040{\pm}.016$) while \fone{} stays near zero ($+.009{\pm}.009$), with a level-shift placebo widening both (suppl.). Overall, the timed action interface pays off when interventions must be localized and composed.

\section{Limitations}
\label{sec:limitations}

Our experiments target moderate-scale models ($9$M--$25$M predictor parameters); although the contrasts replicate at $4\times$ capacity (\S\ref{sec:scale}), scaling to foundation-model sizes remains untested. The method also relies on externally provided event onsets (rule-parsed on CAF-7M), leaving ambiguous or noisy timing for future work. While \fplus{} isolates onset information before one-shot fusion, our controls do not separately ablate timeline placement, query-dependent access, and causal masking, nor do they include a matched query-dependent, causally masked fusion baseline. Evaluating exact causal effects requires synthetic or injected interventions: \realcw{} pairs real dynamics with injected effects whose families appear in training, whereas observational CAF-7M tests only forecast benefit (where fusion wins). Our selection experiments evaluate discrete candidate menus inside the exact simulator rather than closed-loop control, and on demand response, choosing the top-ranked schedule still incurs higher regret than taking no action for every model. Finally, event texts use a frozen sentence encoder rather than end-to-end training.

\section{Conclusion}

Treating timed language interventions as \emph{actions} on a latent time-series world model, rather than one-shot fused features, improves causal attribution, preserves CRPS text benefit at $4\times$ capacity, strengthens schedule ranking as interventions compose, and enables discrete-menu intervention selection. Across our experiments, this advantage follows an empirical composition law motivated by our timing lower bound and verified by timing-knockout and onset-informed controls: modest for a single event, reversed on purely observational context, and widest under multi-event dynamical composition. Relative to one-shot fusion, providing onset timestamps suffices for ranking purely additive effects, while the causal timeline interface retains the advantage on dynamical compositions, pre-onset localization, and timed demand-response ranking; isolating query-dependent temporal fusion remains an open question. In short, fusion reads correlational context, whereas actuation models context that \emph{acts} on the future.

\section*{Acknowledgments}
This research was supported by Aalborg University and Helix Lab in Denmark under the Novo Nordisk Fonden through project grant number 224611.

\bibliography{refs}

\clearpage
\appendix
\setcounter{figure}{0}
\setcounter{table}{0}
\renewcommand{\thefigure}{A\arabic{figure}}
\renewcommand{\thetable}{A\arabic{table}}
\section*{Technical Appendix}

\section{Proof of Proposition 1 and Extensions}
\label{sec:proof}

\paragraph{Setting.} Horizon $[0,H)$; schedule $S=\{(u_j,\tau_j)\}_{j=1}^{K}$; scalar trajectory
$z^*(t;S)=b(t;c)+\sum_j \psi(t-\tau_j;u_j)\in\mathbb{R}$ (for vector latents, replace squares by squared norms) with causal shapes ($\psi(s;u)=0,\ s<0$); level shifts
$\psi(s;u)=m(u)\mathbf{1}[s\ge0]$. Onset-blind summary class $\mathbb{F}$: $\hat z_f(t)=f\big(t,c,\sigma(u_{1:K})\big)$
with $\sigma$ permutation-invariant in contents and independent of onsets (this restricts information, not fusion architectures generally; \fplus{} lies outside $\mathbb{F}$ by design). Idealized actuation class $\mathbb{A}$:
$\hat z_g(t)=g(t,c,S)$, event $j$ influencing only $t\ge\tau_j$.

\paragraph{Proof of Prop.~1.} Condition on the information available to any $f\in\mathbb{F}$: the context
$c$ and the summary $\sigma(u_{1:K})$, which is independent of the onsets $\tau_{1:K}$. Since $\sigma$ is a function of the contents, the risk of $f$ is at least that of the best predictor given the full contents $u_{1:K}$, which for squared loss is the conditional mean
\begin{align*}
\bar z(t) &= \mathbb{E}\big[z^*(t;S)\mid c,u_{1:K}\big]\\
 &= b(t;c)+\textstyle\sum_j m_j\Pr[\tau_j\le t]\\
 &= b(t;c)+\textstyle\sum_j m_j\,\tfrac{t}{H},
\end{align*}
and every $f\in\mathbb{F}$ has risk at least that of $\bar z$. The residual risk at time $t$ is the
conditional variance of $z^*(t;S)$; by independence of the onsets,
\[
\mathrm{Var}\Big[\textstyle\sum_j m_j \mathbf{1}[\tau_j\le t]\Big]
=\textstyle\sum_j m_j^2\, p(t)\big(1-p(t)\big),
\]
where $p(t)=t/H$.
Integrating over the horizon, $\int_0^H p(1-p)\,dt = H\big(\tfrac12-\tfrac13\big)=\tfrac{H}{6}$, giving
$\mathbb{E}_S\!\int_0^H(\hat z_f - z^*)^2 dt \ge \tfrac{H}{6}\sum_j m_j^2$. For $\mathbb{A}$: the
block-causal interface exposes each indicator response $\mathbf{1}[t\ge\tau_j]$, so with a universal
approximator $g$ the true process is realizable and the infimum risk is $0$. \hfill$\square$

\paragraph{General causal shapes.} For arbitrary causal $\psi$, the same argument yields the bound
$\sum_j \mathbb{E}\big\|\psi(\cdot-\tau_j;u_j)-\mathbb{E}_{\tau}\psi(\cdot-\tau;u_j)\big\|^2_{L^2[0,H)}$
 (the onset-variance of each effect), strictly positive whenever $\psi(\cdot;u_j)\not\equiv0$ and the
onset distribution is non-degenerate; it again sums (grows linearly) over independent events.

\paragraph{Derivation for Corollary 1.} Let $Y(S)$ be the true outcome score of schedule $S$ in
goal-conditioned planning (the distance of $z^*(\cdot\,;S)$ to the goal) and let
$\nu(S)=\mathbb{E}[\,Y(S)\mid u_{1:K}]$ be its onset-marginal. Any $f\in\mathbb{F}$ produces a score
$\hat Y(S)$ that is measurable with respect to contents alone, so
$\mathrm{Cov}(\hat Y,Y)=\mathrm{Cov}(\hat Y,\nu)$ and
\[
\mathrm{corr}(\hat Y,Y)=\mathrm{corr}(\hat Y,\nu)\sqrt{\mathrm{Var}(\nu)/\mathrm{Var}(Y)}\le\sqrt{1-\rho_K},
\]
where $\rho_K=1-\mathrm{Var}(\nu)/\mathrm{Var}(Y)$ is the share of between-schedule outcome variance
attributable to onsets. Under the
level-shift model, the onset-attributable component of trajectory variance is the sum over events of
each effect's onset variance (as in Prop.~1), so it grows additively with $K$. The bound is stated for
Pearson correlation; the Spearman statistic we report tracks it empirically (Table~3 of the main paper).

\paragraph{Scope.} Under fixed total magnitude ($m_j{=}m/K$), the Prop.~1 bound becomes $Hm^2/(6K)$ and shrinks as $1/K$, so it does not predict the matched-severity growth in \S\ref{sec:matchmag}; we treat Prop.~1 and Cor.~1 as motivation for the empirical composition trend rather than a derivation of Spearman gaps ($\rho_K$ is not measured directly). Multiplicative/state-dependent effects (variance regimes, saturation) fall outside
the additive family; there fusion fails for the additional reason that \emph{no} additive offset, timed or not, can represent the effect (\S\ref{sec:dyn}).

\paragraph{Implementation gap.} The verbalized texts contain coarse relative onsets (``in about $N$
hours'') observed through a frozen MiniLM embedding \citep{wang2020minilm}, a lossy channel. Empirical fusion therefore sits
between the timing-blind bound and actuation; Prop.~1 explains the trend in $K$, not absolute values.

\paragraph{Numerical check.} The bound is tight, not merely valid. Monte-Carlo risk of the
timing-blind optimum under $\mathrm{Unif}[0,H)$ onsets matches $\tfrac{H}{6}\sum_j m_j^2$ to within
$1.1\%$ at every $K\in\{1,2,3,5,10\}$ and for unequal magnitudes $\{0.5,1,2\}$, while the actuated
predictor's risk is $0$ to machine precision; the general-shape extension is strictly positive for
level shifts ($0.168$), ramps ($0.033$) and exponential pulses ($0.039$). Script and regression test
ship in the code repository.

\section{Benchmark Specifications}
\label{sec:bench}

\paragraph{\synthcw{}.} Episodes of length $T{=}512$ (context $t_c{=}384$, horizon $H{=}128$), $1$--$5$
channels, generated by a latent switching linear SCM (3 regimes drawn from a global archetype bank) with
observation skins across five domains (retail, energy, traffic, clinical, finance). Interventions:
E1 level shift, E2 trend break, E4 transient pulse (additive); E3 variance regime, E6 saturation cap
(state-dependent); E5 regime trigger, E8 mixture (stochastic; branch ground truth); E7 null confounders
(verbalized but causally inert). Each causal event carries onset $\tau$, lag, duration, severity
$\in\{0.5,1,2\}$, sign, channels; $\sim$50\% are announced-future ($t_{\text{text}}<t_c\le\tau$).
Verbalization uses 8 templates per type with paraphrasing; \emph{template halves} are split between
train/val and test. Ground truth per episode: per-event leave-one-out effect vectors (simulate with and
without the event under identical noise), exact counterfactual trajectories for edited event streams
(abduction: shared exogenous noise), and branch mixtures for stochastic events. Test additionally holds
out (type, severity, domain) combinations. Main corpus: 100k/5k/5k episodes; training draws a fixed 60k-episode subsample of train, identical across modes and scales.

\paragraph{\realcw{}.} Real base windows ($T{=}512$) from electricity (15-min), solar (hourly), and M4
(hourly/daily) series, series-disjoint across splits; injected verbalized interventions from the additive
taxonomy plus E7 nulls, using the \synthcw{} verbalizer (energy/finance/retail skins). Because effects
are injected, leave-one-out effect vectors are exact by re-application, and counterfactual streams are
exact. Canonical corpus is additive-only (30k/3k/3k); a state-dependent extension (E3/E6 applied to the
running series; effect-vs-base-fluctuation correlation $0.98$) is used for the ablation in
\S\ref{sec:dyn}. Degenerate near-constant windows are filtered (they destabilize instance normalization). Base-series sources: the M4 competition \citep{makridakis2020m4} and the electricity and solar collections as distributed in the Chronos datasets \citep{ansari2024chronos}, originating from the Monash archive \citep{godahewa2021monash}. Cross-modal alignment coefficient $\lambda_{\text{xmod}}{=}0.2$ in all headline runs; \S\ref{sec:xmod} additionally evaluates \actu{} at $0.5$ and $1.0$ on \realcw{} as a sensitivity check.

\paragraph{Leakage safety and realism.} \realcw{} is leakage-safe \emph{by construction}, which
distinguishes it from retrieval-based LLM-context benchmarks (where recent audits find text published
after the target inflates apparent context benefit \citep{xu2025fidelts}). Our intervention text is \emph{synthesized} from
each injected event's parameters, never retrieved from real news or metadata, so it cannot carry
post-cutoff information about the target window. Time-isolation is explicit: an announced-future event's
text is known at $t_{\text{text}}<t_c\le\tau$ while its effect applies only from $\tau$ onward, so the
forecast sees the announcement before the effect and never sees future outcomes; null confounders (E7)
are verbalized identically but are causally inert, testing over-attribution. Verbalizations are
templated paraphrases across five domains; a manual read of a random sample confirms they are
plausible operational text (grid-operator curtailments, maintenance windows, demand notices). Because
we \emph{inject} rather than retrieve, \realcw{} attains both exact effect ground truth and
leakage-safety, a combination retrieval-based benchmarks cannot offer.

\paragraph{Observational corpus.} A paired observational corpus drawn from CAF-7M
\citep{zheng2026caf}, whose contexts are LLM-generated and whose numerics point into the same
Chronos collections \citep{ansari2024chronos} used by \realcw{}: real windows
(electricity/solar) each paired with one LLM-written scenario text describing an event at a specific
time; event onsets parsed from the text (99\% parseable) and supplied to all models identically. No
counterfactual structure exists, so only forecast-benefit metrics apply (\S\ref{sec:caf}).

\section{Protocols}
\label{sec:protocol}

All Stage-2 comparisons share the frozen Stage-1 encoder, MiniLM embedder \citep{wang2020minilm}, decoder, optimizer (AdamW,
Stage-2 lr $3{\times}10^{-4}$ with batch size 128; Stage-1 lr $5{\times}10^{-4}$ with batch size 256), steps, and data; 7 seeds for all $1\times$ \actu{}, \fone{}, and \fplus{} contrasts (composition, knockout, \synthcw{} attribution/CRPS/M3, planning/DR, and \realcw{} grounding) and 3 elsewhere (\ftwo{}, all $4\times$ runs, dynamical extension, calibration, observational corpus); evaluation on held-out test splits; paired
statistics where applicable. Reported dispersion is the population standard deviation over
seeds ($\mathrm{ddof}{=}0$), in this document and the main paper alike. Test-set evaluations use
$1000$ episodes for CRPS and M3 and $300$--$500$ for attribution; M3, being a ratio of two Monte-Carlo CRPS
estimates, is sensitive to that episode count, so all configurations are evaluated identically and
only matched comparisons are reported. Main scale ($1\times$): encoder $d{=}256$, 6 layers (Stage-1, 20k steps), predictor 6 layers/8 heads (Stage-2, 40k steps on \synthcw{}, 20k on \realcw{}; 9.24M--9.29M parameters across modes). $4\times$ scale: $d{=}512$, 8-layer encoder, identical Stage-1 recipe/data/steps; Stage-2 at 20k (half) and 40k (matched) steps. Counterfactual auxiliary losses are \emph{off} in
all reported runs (an ablation found them harmful; emergent counterfactual behavior is better without
them). Planning evaluations use the exact generator as the true environment (oracle regret $0$);
schedule-ranking pools use 40 random $K$-schedules per episode, identical across models.

\paragraph{Infrastructure.} All experiments ran on a single workstation (NVIDIA RTX PRO 6000
Blackwell GPU, 96\,GB; 32-core AMD Ryzen Threadripper PRO 7975WX CPU; 256\,GB RAM) under Linux, with Python~$\ge$3.11, PyTorch~2.x (CUDA), and NumPy; exact pinned
versions ship in the environment file of the code repository. The full study (all training runs and
evaluations) totals roughly 40 GPU-hours; a single Stage-2 arm trains in under 2 GPU-hours at the main
scale.

\section{Notation, Terminology, and Experiment Roster}
\label{sec:glossary}

\begin{center}
{\small
\setlength{\tabcolsep}{4pt}
\begin{tabular}{ll}
\toprule
$x_{1:t_c}$, $z_{1:n_c}$ & observed context; its patch latents ($e_\theta$) \\
$(u_j,\tau_j)$ & event $j$: text embedding and onset time \\
$S$, $K$ & intervention schedule; number of events in it \\
$H$ & forecast horizon length \\
$\sigma(u_{1:K})$ & onset-blind event summary (fusion) \\
$\mathbb{F}$, $\mathbb{A}$ & onset-blind and actuation predictor classes \\
M1 & sample-CRPS of the forecast (lower better) \\
M2 & CRPS with events masked (enters M3) \\
M3 & context benefit: relative CRPS gain from text \\
$\psi(s;u)$, $m(u)$ & causal effect shape; level-shift magnitude \\
attribution $\cos$ & event-ablation effect vs.\ true effect \\
over-attr.\ ratio & null-event vs.\ causal-event attribution size \\
ranking corr. & Spearman: predicted vs.\ true schedule scores \\
action-ranking & the same, over a single-action planning menu \\
\bottomrule
\end{tabular}}
\end{center}

\paragraph{Experiment roster.} Environments: \synthcw{} (synthetic SCM) and \realcw{} (real series,
injected interventions), each with train/val/test splits; one observational corpus (negative result).
Stage-2 runs: 27 on \synthcw{} (three scale configurations $\times$ three modes $\times$ 3 seeds; Stage-2 40k steps at $1\times$, 20k and 40k at $4\times$), with the $1\times$ composition \actu{}/\fone{} arms at 7 seeds; 9 on canonical \realcw{} (20k steps) with the \actu{}/\fone{} composition and \actu{} $\lambda_{\text{xmod}}{=}0.5$ arms at 7 seeds, 9 on its state-dependent extension, 7 on the observational corpus (3 seeds for \actu{} and \fone{}, 1 for \ftwo{}), the $\lambda_{\text{xmod}}$ sweep, the $4\times$ head-scaling fix (2 arms, \S\ref{app:scale}), plus the head ablation (\S\ref{sec:abl}). The onset-informed control adds 17 runs (7 seeds $\times$ both benchmarks at $1\times$, plus 3 seeds at $4\times$/40k; \S\ref{sec:fplus}); the 7-seed extensions of the 3-seed grids add 8 \synthcw{} and 12 \realcw{} runs beyond the counts above. Evaluations: attribution (250--500 episodes), K-sweep $K\in\{1,2,3,4,6,8,10\}$ (80 episodes, 40-schedule pools), planning (200--300 episodes), demand response (100--200 episodes), uncertainty response (800 episodes).

\section{Full Results}

\subsection{Timing knockout}
\label{sec:knockout}
\begin{table}[ht]
\centering
{\small
\setlength{\tabcolsep}{2pt}
\begin{tabular}{lccccc}
\toprule
$K{=}2$ onsets & \actu{} & \fplus{} & \fone{} & \ftwo{} & gap \\
\midrule
\synthcw{} varied & $0.501$ & $0.421$ & $0.361$ & $0.322$ & $+0.140$ \\
\synthcw{} single & $0.575$ & $0.524$ & $0.485$ & $0.462$ & $+0.090$ \\
\realcw{} varied & $0.348$ & $0.356$ & $0.286$ & $0.133$ & $+0.062$ \\
\realcw{} single & $0.418$ & $0.427$ & $0.382$ & $0.128$ & $+0.036$ \\
\bottomrule
\end{tabular}}
\caption{Schedule-ranking correlation at $K{=}2$ under varied vs.\ a single shared onset. Removing onset variance closes $36$--$42\%$ of the gap (gap $=$ \actu{}$-$\fone{}); fusion gains most
($+0.124/+0.096$ vs.\ \actu{}'s $+0.074/+0.070$), confirming the timing mechanism; the residual is the
content-composition bottleneck. Stacking both manipulations (\fplus{} under the single-onset condition)
leaves $+0.051$ of the \synthcw{} $K{=}2$ gap ($\sim$$64\%$ closed): the floor is content composition.
\fplus{} exceeds \fone{} even at a single shared onset, where the onset feature carries no
between-schedule variance, so part of its value accrues at \emph{training} time (a better-factored
event representation). 7 seeds (\ftwo{} 3).}
\end{table}

\paragraph{The law is not an artifact of additivity.} Prop.~1 assumes additive effects, and \realcw{}'s
canonical corpus is additive; a natural worry is that the composition law merely restates that assumption.
It does not: replacing the planning menu with a \emph{non-additive}, state-dependent family (E6 saturation,
which clips the running series at a recent-high ceiling and is outside Prop.~1's model), on \synthcw{}
checkpoints trained with the full E1--E8 taxonomy, reproduces the signature, and monotonically: the schedule-ranking gap grows
$+0.044\!\to\!+0.112\!\to\!+0.139$ for $K{=}1,2,3$ (\actu{} $0.092/0.151/0.093$ vs.\ \fone{}
$0.048/0.039/{-}0.046$; 7 seeds). The timing knockout, however, does \emph{not} close it: at $K{=}2$
the gap is $+0.112$ with varied onsets and $+0.118$ with a single shared onset, a closure of $-5\%$
against the $36$--$42\%$ measured on the additive family. This is the dissociation Prop.~1's scope
predicts: timing is the mechanism exactly where the proposition applies, while for state-dependent
effects, which no additive offset can represent whether timed or not, the whole bottleneck is content
composition. Seed dispersion is large here ($\pm.05$ to $\pm.11$), so we read the direction and not
the magnitudes. On \realcw{}'s injected
saturation the same test is underpowered (the injected state-dependent effect is too subtle on real base
series for any model to rank; all gaps near zero), which we report as a limitation of the injection, not
evidence against the law.

\subsection{Composition vs.\ magnitude (matched-severity control)}
\label{sec:matchmag}
A $K$-event schedule perturbs the series more than a single event, so the composition law could in
principle restate that larger perturbations are easier to rank. We test this directly: every menu
action's severity is scaled by $1/K$, holding the \emph{total} injected severity constant across $K$
(E1/E4 effects are exactly linear in severity, and a unit test confirms $K$ events at
$\mathrm{sev}/K$ reproduce the total effect of one at $\mathrm{sev}$ to within $2\%$). Evaluation
reuses the trained checkpoints and the same 40-schedule pools; $K{=}1$ has scale $1.0$ and so
reproduces the published cell exactly.

\begin{center}
{\small
\setlength{\tabcolsep}{4pt}
\begin{tabular}{clccc}
\toprule
 & $K$ & \actu{} & \fone{} & matched gap \\
\midrule
\multirow{4}{*}{\synthcw{}}
 & 1 & $0.523{\pm}.033$ & $0.458{\pm}.039$ & $+0.065$ \\
 & 2 & $0.447{\pm}.020$ & $0.314{\pm}.028$ & $+0.133$ \\
 & 3 & $0.452{\pm}.021$ & $0.257{\pm}.037$ & $\mathbf{+0.195}$ \\
 & 4 & $0.289{\pm}.027$ & $0.153{\pm}.020$ & $+0.136$ \\
\midrule
\multirow{4}{*}{\realcw{}}
 & 1 & $0.434{\pm}.031$ & $0.413{\pm}.027$ & $+0.021$ \\
 & 2 & $0.295{\pm}.025$ & $0.237{\pm}.028$ & $+0.058$ \\
 & 3 & $0.309{\pm}.042$ & $0.221{\pm}.020$ & $+0.088$ \\
 & 4 & $0.241{\pm}.021$ & $0.182{\pm}.013$ & $+0.059$ \\
\bottomrule
\end{tabular}}
\end{center}

\noindent Per-event severity is $1/K$ of the standard menu, so total injected severity is constant
down each block. These gaps retain $100/95/126/82\%$ (\synthcw{}) and $100/94/92/63\%$ (\realcw{})
of the corresponding unmatched gaps in Table~\ref{tab:fplus}.

\paragraph{Result.} In the clean regime ($K{\le}3$) the law is unaffected: the gap grows on both
benchmarks with total magnitude fixed, and the \emph{relative} advantage is \emph{larger} than
unmatched at every composed $K$ (\synthcw{} $42\%$/$76\%$ vs.\ $39\%$/$43\%$; \realcw{}
$24\%$/$40\%$ vs.\ $22\%$/$30\%$); on \synthcw{} the matched $K{=}3$ gap exceeds the unmatched one.
Paired over the 7 shared seeds, \actu{} exceeds \fone{} in all 7 at every \synthcw{} $K{\ge}2$
(Wilcoxon $p{=}0.008$, its floor; Welch $p{\le}1.2{\times}10^{-5}$) and on \realcw{} at $K{=}2$
(7/7, $p{=}0.008$) and $K{=}3$ (6/7, $p{=}0.016$); \realcw{} $K{=}1$ is \emph{not} significant
(5/7, $p{=}0.19$), consistent with $K{=}1$ being where actuation does not pay.

\paragraph{Scope of the control.} Beyond $K{=}3$ the control itself degrades, for a reason unrelated
to composition: training severities are $\{0.5,1.0,2.0\}$, so $\mathrm{sev}/K$ falls below the
training minimum for two of three menu levels at $K{=}4$ and for all three from $K{=}6$
($\{0.05,0.1,0.2\}$ at $K{=}10$). Deep-$K$ matched conditions are therefore doubly out of
distribution, in event count \emph{and} severity, and both classes fall toward the noise floor
(\synthcw{} $K{=}10$: \actu{} $0.266$, \fone{} $0.142$), so the absolute gap plateaus near
$+0.12$--$0.15$ while the relative advantage keeps climbing (to $+107\%$ at $K{=}8$). We therefore
scope this control to $K{\le}3$ and do not read the deep-$K$ rows as evidence against the law. That
$69$--$82\%$ of the deep-$K$ gap survives matching does indicate a modest part of the headline growth
beyond $K{=}3$ is total magnitude; the $K{\le}3$ growth is essentially all composition. \realcw{} is
the cleaner instrument here, its menu being E1/E4 only, both exactly linear in severity, whereas
\synthcw{}'s also contains E3 variance ($\propto\sqrt{1+\mathrm{sev}}$).

\subsection{Timing information vs.\ causal interface (\fplus{})}
\label{sec:fplus}

\paragraph{Definition.} \fplus{} is \fone{} with one addition: each event token receives its onset
$\tau_j$ as a sinusoidal feature (the predictor's RoPE frequency family, $\omega_i=10000^{-2i/d}$)
through a learned rank-32 projection ($+16$k parameters, $+0.2\%$), added \emph{before} the one-shot
cross-attention fusion. Everything else is identical to \fone{}: fused once into the context, no
query-time gating, no block-causal mask. \fplus{} therefore holds actuation's \emph{information} under
fusion's \emph{interface}; it lies outside the timing-blind class $\mathbb{F}$ of Prop.~1 by design
(the predictor sees query time and a summary containing $\tau$, so $m\,\mathbf{1}[t\ge\tau]$ is
representable), so it does not contradict the theorem; it empirically separates interface from
information. To our knowledge no published \emph{text}-fusion forecaster consumes numeric event onsets;
\fplus{} is a mechanism probe we construct, not a missing baseline. Training recipe, data, budget, and seeds (7) match \fone{} exactly; Table~\ref{tab:fplus} gives the full sweep.

\begin{table}[ht]
\centering
{\footnotesize
\setlength{\tabcolsep}{2pt}
\begin{tabular}{clcccc}
\toprule
 & $K$ & \actu{} & \fplus{} & \fone{} & $\Delta$ \\
\midrule
\multirow{7}{*}{\synthcw{}}
 & 1 & $0.523{\pm}.033$ & $0.460{\pm}.024$ & $0.458{\pm}.039$ & $+0.063$ \\
 & 2 & $0.501{\pm}.015$ & $0.421{\pm}.024$ & $0.361{\pm}.027$ & $+0.080$ \\
 & 3 & $0.515{\pm}.013$ & $0.435{\pm}.020$ & $0.360{\pm}.019$ & $+0.080$ \\
 & 4 & $0.475{\pm}.033$ & $0.397{\pm}.031$ & $0.310{\pm}.021$ & $+0.078$ \\
 & 6 & $0.483{\pm}.020$ & $0.385{\pm}.034$ & $0.290{\pm}.026$ & $+0.098$ \\
 & 8 & $0.448{\pm}.030$ & $0.355{\pm}.035$ & $0.246{\pm}.015$ & $+0.093$ \\
 & 10 & $0.441{\pm}.029$ & $0.360{\pm}.024$ & $0.262{\pm}.012$ & $+0.081$ \\
\midrule
\multirow{7}{*}{\realcw{}}
 & 1 & $0.434{\pm}.031$ & $0.444{\pm}.022$ & $0.413{\pm}.027$ & $-0.010$ \\
 & 2 & $0.348{\pm}.028$ & $0.356{\pm}.023$ & $0.286{\pm}.022$ & $-0.008$ \\
 & 3 & $0.416{\pm}.027$ & $0.389{\pm}.023$ & $0.320{\pm}.016$ & $+0.027$ \\
 & 4 & $0.409{\pm}.025$ & $0.397{\pm}.021$ & $0.316{\pm}.022$ & $+0.012$ \\
 & 6 & $0.429{\pm}.014$ & $0.378{\pm}.016$ & $0.302{\pm}.017$ & $+0.051$ \\
 & 8 & $0.378{\pm}.026$ & $0.366{\pm}.018$ & $0.293{\pm}.013$ & $+0.012$ \\
 & 10 & $0.398{\pm}.015$ & $0.374{\pm}.021$ & $0.272{\pm}.021$ & $+0.024$ \\
\bottomrule
\end{tabular}}
\caption{Full composition sweep with the onset-informed control (schedule-ranking correlation; $\Delta$ $=$ \actu{}$-$\fplus{}; 7 seeds
throughout; $K{>}3$ exceeds the training event range of 1--3 causal events for every model). \synthcw{}:
\actu{} leads \fplus{} by $+0.06$--$0.10$ at every $K$ (each point $\ge$\,$3\sigma$). \realcw{}: tie at
$K{\le}2$; \actu{} ahead at all five $K{\ge}3$ points. Against \fone{}, the 7-seed ranges are
\emph{disjoint} at every $K{\ge}4$ on both benchmarks (worst \actu{} seed above best \fone{} seed;
margins $+0.010$ to $+0.135$).}
\label{tab:fplus}
\end{table}

\paragraph{Statistics.} \realcw{}, \actu{} vs.\ \fplus{}: per-$K$ Welch tests reach significance at
$K{=}6$ ($p{<}.001$) and $K{=}10$ ($p{=}.044$); the seed-level aggregate (each seed's mean over
$K{\in}\{4,6,8,10\}$, respecting across-$K$ seed correlation) gives \actu{} $0.403$ vs.\ \fplus{}
$0.379$: gap $+0.024$, Welch $t{=}2.70$, $p{=}0.021$ (Mann--Whitney $p{=}0.030$). The same test
against \fone{} gives $+0.107$, $p{=}1.7{\times}10^{-7}$. The \realcw{} gap does not grow beyond
$K{=}3$ (slope $\approx$ 0): a small constant interface advantage at larger $K$, not a widening one. On
\synthcw{} every per-$K$ gap exceeds $3\sigma$.

\paragraph{Decomposition (\synthcw{}, $K{=}2$, gap $0.140$).} Giving fusion the onsets closes $43\%$
($0.361\!\to\!0.421$); removing timing variance from the task closes $36\%$ (knockout); stacking both
leaves $+0.051$ ($\sim$$64\%$ closed). Two independent manipulations, adding the information to the
model and deleting its usefulness from the task, converge on the same timing share, and the stacked
residual isolates the content-composition floor.

\paragraph{Ranking parity is not causal-response parity.} The event-locked response protocol of the
main paper's qualitative figure, run on \realcw{} (101 announced level shifts, seed-0 checkpoints):

\begin{center}
{\small
\begin{tabular}{lcc}
\toprule
 & pre-onset & post-onset \\
\midrule
truth & $+0.000$ & $+1.002$ \\
\actu{} & $+0.005$ & $+0.350$ \\
\fplus{} & $+0.068$ & $+0.310$ \\
\fone{} & $+0.049$ & $+0.258$ \\
\bottomrule
\end{tabular}}
\end{center}

\fplus{} ranks schedules near \actu{} on \realcw{} while applying $\sim$$14\times$ more of its response
\emph{before} the announced onset ($+.068$ vs.\ $+.005$): pool-ranking integrates over the horizon and
forgives the smear; the response curve does not. \actu{}'s near-zero pre-onset response is structural
(the block-causal mask), not learned. This temporal incorrectness has a control cost: \actu{} beats
\fplus{} on the timed $K{=}2$ demand-response task ($0.311$ vs.\ $0.256{\pm}.031$, Welch $p{=}0.005$),
where \fplus{}'s gain over \fone{} ($0.230$) is itself not significant ($p{=}0.14$); on \synthcw{}
single-action planning the onset feature buys nothing at all (\fplus{} rank $0.656{\pm}.023$ vs.\
\fone{} $0.660{\pm}.017$; \actu{} $0.718{\pm}.017$; 7 seeds; Table~5 of the main paper).

\paragraph{Attribution.} In a same-pool 7-seed re-evaluation of \synthcw{} test attribution
(all modes in one run), \fplus{} aligns with true effects no better than \fone{} (attr.\ $\cos$
$0.153{\pm}.013$ vs.\ $0.161{\pm}.025$; \actu{} $0.213{\pm}.032$) and sits between the two on
null-robustness (over-attr.\ $0.323$ vs.\ \actu{} $0.278$, \fone{} $0.465$). The same holds on
\realcw{} (7 seeds, 500 test episodes, all modes at the default $\lambda_{\text{xmod}}{=}0.2$): \fplus{} $0.308{\pm}.026$ equals
\fone{} $0.308{\pm}.020$, below \actu{} $0.346{\pm}.021$ (over-attr.\ $0.426$ and $0.439$ vs.\ \actu{}'s $0.368$). The onset feature does not improve
\emph{causal} use of events, only schedule ranking.

\paragraph{Forecast-time context use.} On \synthcw{} at $1\times$, \fplus{} nearly matches \actu{} in absolute CRPS
(M1 $0.362{\pm}.004$ over 7 seeds vs.\ \actu{} $0.360{\pm}.004$, \fone{} $0.371{\pm}.007$) and is the only fusion variant with positive context benefit at that scale (M3 $+.016{\pm}.007$ vs.\ \fone{}'s $-.001{\pm}.006$ and \actu{}'s $+.021{\pm}.009$). On \realcw{}, where effects are additive and
reconstructible from (content, onset), \fplus{} extracts the largest forecast benefit of any mode
(M3 $+.111{\pm}.037$): information suffices there, matching the shallow composition sweep. At
$4\times$/40k, however, \fplus{}'s context benefit falls to zero like \fone{}'s (M3
$+.001{\pm}.004$ vs.\ $-.005{\pm}.001$; \actu{} $+.024$; 3 seeds) while its schedule ranking
survives ($0.432/0.425/0.436$ at $K{=}1,2,3$, between \fone{} and \actu{}; \actu{}$-$\fplus{} gap
$+0.03$--$0.05$): at higher capacity, forecast-time context use and differential schedule response
dissociate even when onsets are supplied.

\subsection{Scale robustness (all configurations)}
\label{app:scale}

The full scale-robustness numbers appear below, across the three (capacity, budget) configurations, with the composition gap, context benefit, attribution, and decoded CRPS; the main paper gives an abridged version.

\begin{table}[ht]
\centering
{\small
\setlength{\tabcolsep}{2pt}
\begin{tabular}{lccc}
\toprule
  & $1{\times}$/40k & $4{\times}$/20k & $4{\times}$/40k \\
\midrule
rank $K{=}1$ & $.523/.458$ & $.463/.376$ & $.484/.374$ \\
rank $K{=}2$ & $.501/.361$ & $.412/.293$ & $.451/.348$ \\
rank $K{=}3$ & $.515/.360$ & $.445/.303$ & $.482/.342$ \\
gap at $K{=}1$ & $+0.065$ & $+0.087$ & $+0.110$ \\
gap at $K{=}2$ & $+0.140$ & $+0.119$ & $+0.103$ \\
gap at $K{=}3$ & $+0.155$ & $+0.142$ & $+0.140$ \\
\midrule
M3 \actu{} & $+.021{\pm}.009$ & $+.023{\pm}.003$ & $+.024{\pm}.005$ \\
M3 \fone{} & $-.001{\pm}.006$ & $-.000{\pm}.002$ & $-.005{\pm}.001$ \\
\midrule
attr.\ $\cos$ \actu{} & $.213{\pm}.032$ & $.131{\pm}.025$ & $.183{\pm}.011$ \\
attr.\ $\cos$ \fone{} & $.161{\pm}.025$ & $.118{\pm}.014$ & $.123{\pm}.008$ \\
over-attr.\ \actu{}/\fone{} & $.28/.47$ & $.27/.52$ & $.30/.49$ \\
\midrule
M1 (abs.\ CRPS) \actu{} & $0.360$ & $0.431$ & $0.420$ \\
M1, heads ${\propto}\,d$ & n/a & $0.353$ & n/a \\
\bottomrule
\end{tabular}}
\caption{Contrasts replicate across a $4\times$ capacity and $2\times$ budget change; fusion's context
benefit is $\approx0$ at every scale (absolute ranking correlations preserved at $4\times$/40k). Absolute decoded CRPS is worse at $d{=}512$ with the original heads, but this
is a head-capacity artifact: the flow and decoder heads kept their $1\times$ widths while $d$ doubled.
Scaling them with $d$ ($+11$M head params) at the $4\times$/20k budget recovers $1\times$-level CRPS ($0.353{\pm}.005$ over 3 seeds)
while the actuation$<$fusion contrast holds (\fone{} $0.363$, 2 of 3 seeds). The $1\times$/40k rows use 7 seeds (Tables~2 and~3 of the main paper); all $4\times$ numbers are 3 seeds.}
\end{table}

\subsection{Planning and demand response}

The full planning and demand-response results appear below: menus of 46 timed actions on \synthcw{} and 37 on \realcw{}, scored by both top-ranked selection regret against the goal and the Spearman correlation of predicted with true schedule outcomes; the main paper interprets them.

\begin{table*}[ht]
\centering
{\small
\setlength{\tabcolsep}{6pt}
\begin{tabular}{lcccc}
\toprule
 & \actu{} & \fplus{} & \fone{} & \ftwo{} \\
\midrule
\synthcw{} regret $\downarrow$ & $\mathbf{0.754{\pm}.040}$ & $0.851{\pm}.036$ & $0.855{\pm}.019$ & $0.899{\pm}.049$ \\
\synthcw{} act.-rank $\uparrow$ & $\mathbf{0.718{\pm}.017}$ & $0.656{\pm}.023$ & $0.660{\pm}.017$ & $0.596{\pm}.073$ \\
\realcw{} regret $\downarrow$ & $0.765{\pm}.051$ & $0.794{\pm}.030$ & $0.902{\pm}.028$ & $1.012{\pm}.030$ \\
\realcw{} act.-rank $\uparrow$ & $0.531{\pm}.030$ & $0.517{\pm}.033$ & $0.502{\pm}.030$ & $0.194{\pm}.125$ \\
DR magnitude $K{=}1$ $\uparrow$ & $0.236{\pm}.017$ & $0.211{\pm}.061$ & $0.216{\pm}.035$ & $0.050{\pm}.042$ \\
DR load-shift $K{=}2$ $\uparrow$ & $\mathbf{0.311{\pm}.023}$ & $0.256{\pm}.031$ & $0.230{\pm}.026$ & $0.090{\pm}.044$ \\
\bottomrule
\end{tabular}}
\caption{Goal-conditioned planning (7 seeds; \ftwo{} 3 throughout; references: no-op/random regret
$0.991$/$1.124$ on \synthcw{}, $0.976$/$1.146$ on \realcw{}). Actuation attains the lowest selection regret on both benchmarks; \ftwo{}'s \realcw{} regret is no better than
no-op, i.e., a context-ignoring fusion cannot plan there. The \emph{demand-response} top-ranked regrets (unlike the single-action selection regrets) are
optimizer-curse-dominated, so ranking is the informative statistic there. Demand
response: the two are comparable at a single curtailment magnitude ($K{=}1$); timed mixed-sign
load-shifting ($K{=}2$) is the composition regime, where actuation wins, including over \fplus{}
($p{=}0.005$). For completeness, the demand-response top-ranked regrets (also printed in Table~5 of the main paper) are
\actu{} $0.708{\pm}.032$, \fplus{} $0.768{\pm}.037$, \fone{} $0.789{\pm}.036$, \ftwo{}
$0.824{\pm}.021$ at $K{=}1$ (no-op $0.666$) and \actu{} $1.062{\pm}.054$, \fplus{}
$1.127{\pm}.038$, \fone{} $1.203{\pm}.034$, \ftwo{} $1.281{\pm}.032$ at $K{=}2$ (no-op
$0.983$): every model's top-ranked selection is worse than doing nothing, actuation least so, and
the model ordering matches the ranking ordering exactly. This is the optimizer's curse, not a
model failure: with 200 episodes and a discrete menu, choosing the minimum of a noisy predicted
outcome systematically selects schedules whose benefit was overestimated, and the resulting
bias exceeds the true achievable gain on this task. Ranking correlation is therefore the
decision-relevant statistic here, and we report both metrics for completeness. All modes share the archived 200-episode pools on both benchmarks (with \fplus{} evaluated on identical pools in the same run).}
\end{table*}

\subsection{Event-grounding sensitivity on \realcw{}}
\label{sec:xmod}
At the unmodified \synthcw{} default ($\lambda_{\text{xmod}}{=}0.2$, 7 seeds, 500 test episodes), converged 20k-step \actu{} checkpoints achieve attribution $\cos$ $0.346{\pm}.021$ and over-attribution ratio $0.368{\pm}.041$, ahead of \fone{} ($0.308{\pm}.020$, over-attr.\ $0.439{\pm}.020$), \fplus{} ($0.308{\pm}.026$, over-attr.\ $0.426{\pm}.018$), and \ftwo{} ($0.166{\pm}.098$, 3 seeds). To test sensitivity to the cross-modal alignment weight, we additionally retrained \actu{} at $\lambda_{\text{xmod}}\in\{0.5,1.0\}$ and evaluated all finished 20k-step checkpoints on a matched 300-episode test pool: alignment is insensitive across weights ($\lambda_{\text{xmod}}{=}0.2$: $0.351{\pm}.014$, over-attr.\ $0.366{\pm}.043$, 7 seeds; $0.5$: $0.354{\pm}.018$, over-attr.\ $0.403{\pm}.021$, 7 seeds; $1.0$: $0.353{\pm}.030$, over-attr.\ $0.419{\pm}.028$, 3 seeds; vs.\ \fone{} at $0.2$: $0.313{\pm}.029$, over-attr.\ $0.469{\pm}.027$, 7 seeds). The $0.2$ default therefore gives the strongest null-robustness and is used across all headline composition, knockout, and selection runs. (An earlier review draft reported an under-grounding deficit of $0.125$ at $\lambda_{\text{xmod}}{=}0.2$ and over-regularization at $1.0$; auditing run logs traced both to evaluating intermediate checkpoints before the 20k-step runs finished, and both disappear at convergence.) \fone{}'s near-equal alignment also comes with a larger attribution magnitude ($3.33$ vs.\ $2.26$ for \actu{}): stronger over-response rather than higher correctness. Even at convergence, we treat real single-event causal use as a modest edge; the decisive separation is composition (Table~3 of the main paper).

\subsection{Observational corpus: fusion wins (negative)}
\label{sec:caf}
On the paired CAF-7M scenario-text corpus \citep{zheng2026caf} (one correlational text per window; no counterfactual structure),
\fone{} extracts more forecast benefit than \actu{} (M3 $+0.016$ vs.\ $+0.002$; paired
$p{=}2.8{\times}10^{-49}$ over $3{,}000$ windows $\times$ 3 seeds, pooled), with equal absolute CRPS. The headline runs
supply the parsed onsets to all models identically; a timing-blind variant (every event pinned to the
context boundary) gives the same outcome. Purely correlational, single-event context is fusion's
regime; we report this as the scope boundary it is.

\paragraph{Why fusion wins there.} The negative is consistent with the mechanism rather than merely
bounding it. Prop.~1's penalty is $\int_0^H \mathrm{Var}[\mathbf{1}\{\tau\le t\}]\,dt=\int_0^H
F(t)(1{-}F(t))\,dt$: it equals $H/6$ (factor $0.167$) under $\mathrm{Unif}[0,H)$ and $0$ under a
degenerate onset. On the empirical onset distributions the observational corpus reaches only
$0.080$, $48\%$ of the uniform value, against \realcw{}'s $0.127$ ($76\%$); its onset fraction has
mean $0.107$ and \emph{median} $0.00$, so at least half its events are already in effect when the
horizon begins, whereas \realcw{}'s average $0.430$. The corpus also pairs exactly one text with each
window, so $K{=}1$ and there is no within-window onset contrast to compose. Fusion wins precisely
where both quantities the theory turns on are minimized. The dominant factor is $K{=}1$, the low end
of the composition law where the main paper already reports the advantage is small or reversed; the
$1.6\times$ difference in timing variance is real but not by itself large.

\paragraph{LLM-oriented benchmark scan.} We scanned LLM-oriented context-forecasting benchmarks as
candidate real-data tests, including CiK \citep{williams2024cik} and LEAF-class event benchmarks
\citep{leaf2026}. All pair each window with correlational context and score forecast benefit, the
regime above, and none provide interventional or counterfactual ground truth, so they cannot
adjudicate \emph{causal} use of events; they additionally reward LLM-grade world-knowledge reasoning,
a capability mismatch for 9M-parameter world models. We confirmed this directly: when run zero-shot on CiK
tasks and scored by CiK's region-of-interest CRPS, our world model scores $3$--$28\times$ worse than a general
time-series foundation model (Chronos), i.e.\ it does not transfer to general forecasting; the
mismatch is real, not hypothetical. We therefore cite these benchmarks as related work and use
\realcw{} as the interventional real-data evaluation.

\subsection{State-dependent interventions and uncertainty response}
\label{sec:dyn}
Mean-based attribution is blind to (near) zero-mean effects: on the E3/E6 extension every model scores
$\approx0$ attribution $\cos$ on state-dependent events. An interval-width analysis (the log of the
with/without-event predictive-std ratio) is the appropriate probe: for announced volatility events, \actu{} widens its predictive interval $\sim$$4\times$ more than
\fone{} (log-width ratio $+0.040{\pm}.016$ vs.\ $+0.009{\pm}.009$, the latter not distinguishable from
zero over 3 seeds); a level-shift placebo widens both
models' intervals ($+0.045$ vs.\ $+0.034$), so the contrast reflects event-type-specific response, not
a general widening bias. Mixed additive+state-dependent training also destabilized actuation's
single-event grounding, so the canonical \realcw{} is additive-only and E3/E6 form this ablation.

\subsection{Calibration}
Empirical coverage on \synthcw{} test ($1{,}000$ episodes; 7 seeds at $1\times$, 3 seeds for \ftwo{} and all $4\times$ runs) shifts with capacity and budget: at $1\times$/40k all classes \emph{under}-cover (\actu{} $0.690{\pm}.013$ / $0.791{\pm}.012$ at the $80\%$ and $90\%$ nominal levels, \fplus{} $0.679$/$0.781$, \fone{} $0.666$/$0.769$, \ftwo{} $0.685$/$0.786$), at $4\times$/20k all \emph{over}-cover (\actu{} $0.857$/$0.928$, \fone{} $0.847$/$0.918$, \ftwo{} $0.846$/$0.917$), and at $4\times$/40k all move close to nominal (\actu{} $0.786$/$0.875$, \fplus{} $0.800$/$0.884$, \fone{} $0.776$/$0.868$, \ftwo{} $0.796$/$0.879$). The spread \emph{across} interfaces at any configuration is at most $0.024$, much smaller than the shared shift from nominal at $1\times$ and $4\times$/20k, so miscalibration is a property of the shared flow head and schedule rather than of the text interface and does not confound the actuation--fusion contrast; \actu{} is closest to nominal at $1\times$. Sharpening the heads is orthogonal future work.

\subsection{Additional ablations}
\label{sec:abl}
Flow vs.\ deterministic head: the stochastic head dominates on CRPS (paired $p{<}10^{-100}$).
Counterfactual auxiliary losses (delta-match, contrastive, direction): harmful to forecast quality and
context use; counterfactual behavior is better \emph{emergent} than supervised. Stage-1 scale-blindness:
without patch-statistics inputs and a scale target, per-token normalization erases level and volatility
information, leaving a linear regime probe on frozen latents near chance; restoring patch statistics and the scale target fixes this without degrading forecast quality.

\section{Reproducibility}
The code repository contains the implementation, deterministic generators,
dataset/model configurations, training and evaluation scripts, pinned top-level dependencies, tests,
figure scripts, and retained aggregate evaluation outputs. Its README maps paper results to commands
and artifacts. Large generated corpora and trained checkpoints are omitted for size; the corpora are
rebuilt from fixed seeds and named public base-series configurations, and the checkpoints can be
retrained from the supplied configurations. \actu{}, \fone{}, and \fplus{} use seven seeds for all
$1\times$ contrasts (composition, knockout, \synthcw{} attribution/CRPS/M3, intervention selection,
demand response, and \realcw{} grounding); \ftwo{} and the remaining comparisons ($4\times$ scale,
dynamical extension, calibration, observational corpus) use three seeds, as marked in the
corresponding captions.

\end{document}